\documentclass{article}
\usepackage{graphicx}
\usepackage{booktabs}
\usepackage{multirow}
\usepackage{caption}
\usepackage{titlesec}
\usepackage{amsmath}

\usepackage[final]{corl_2026} 

\usepackage{amsmath}
\usepackage{amssymb}

\makeatletter

\renewcommand{\paragraph}{\@startsection{paragraph}{4}{0pt}
  {0pt}
  {-0.5em}
  {\normalfont\normalsize\bfseries}}
\makeatother

\title{GSWAM: A Unified Gaussian World Action Model for Robotic Manipulation}

\author{
\textbf{Chengzhi Zhao}$^{1*}$ \quad
\textbf{Hongbo Duan}$^{2*}$ \quad
\textbf{Yueyang Weng}$^{1}$ \quad
\textbf{Xiaopeng Zhang}$^{1}$ \\
\textbf{Yongjin Mu}$^{1}$ \quad
\textbf{Bin Qian}$^{2}$ \quad
\textbf{Yanjie Li}$^{1\dagger}$ \\[0.5em]
$^{1}$Harbin Institute of Technology, Shenzhen \quad
$^{2}$Tsinghua University, Shenzhen \\
{\small $^*$Equal contribution \quad
$^\dagger$Corresponding author}
}

\begin{document}
\maketitle

\begin{abstract}
World action models (WAMs) provide a promising learning paradigm for robotic manipulation by jointly modeling future observations and robot actions. However, most existing methods operate in 2D image spaces, making it difficult to explicitly capture spatial scene dynamics, maintain cross-view geometric consistency, and effectively align visual observations with robot actions. To address this, we propose GSWAM, a world action model based on 3D Gaussian Splatting (3DGS), which jointly models scene dynamics and robot actions in a unified 3D space. We first compress 3DGS scenes into geometrically consistent latent representations using a Gaussian variational autoencoder (GSVAE). Furthermore, we align scenes and actions within a shared 3D-anchored space, enabling GSWAM to explicitly model the joint distribution between 3D scene dynamics and robot actions. Based on this representation, we design a 3D-anchor-based spatial diffusion transformer to model spatial interactions between scenes and actions. To accommodate their different generative characteristics, we further employ decoupled flow timesteps for the two modalities, allowing the model to jointly learn scene-action generation and action-conditioned future scene prediction. Experiments on both simulated and real-world robotic manipulation tasks demonstrate that GSWAM outperforms representative existing methods in both action generation and future scene prediction. Project website: \url{https://xyz1206.github.io/GSWAM/}
\end{abstract}

\keywords{Robotic Manipulation, World Action Model, 3D Gaussian Splatting} 


\section{Introduction}
	
In recent years, Vision-Language-Action models (VLAs)~\cite{kim2024openvla,brohan2022rt,brohan2023rt2,bjorck2025gr00t,black2024pi0,black2025pi05,qu2025spatialvla,wang2025univla} and World Action Models (WAMs)~\cite{ye2026dreamzero,li2026causalworld,yuan2026fastwam,bi2025motus,kim2026cosmos,zhu2025unifiedworldmodels,li2025uva,cen2025worldvla} have made significant progress in robot learning. WAMs learn physical dynamics by predicting future observations, thereby connecting current control decisions with future physical evolution. However, most existing WAMs still operate in 2D image spaces, lacking the ability to model spatial physical dynamics. Although 2D images capture rich appearance changes, they cannot explicitly represent the 3D geometric relationships essential for manipulation, such as object positions and multi-view consistency. As a result, even visually plausible future videos may lead to inconsistent control targets across viewpoints. Moreover, 2D WAMs suffer from a modality-alignment gap: visual observations lie in pixel space, whereas robot actions are defined in joint space or the 3D pose space of the end effector, leaving their correspondence to be learned implicitly from data.

\begin{figure*}[t]
    \centering  
    \includegraphics[width=0.98\textwidth]{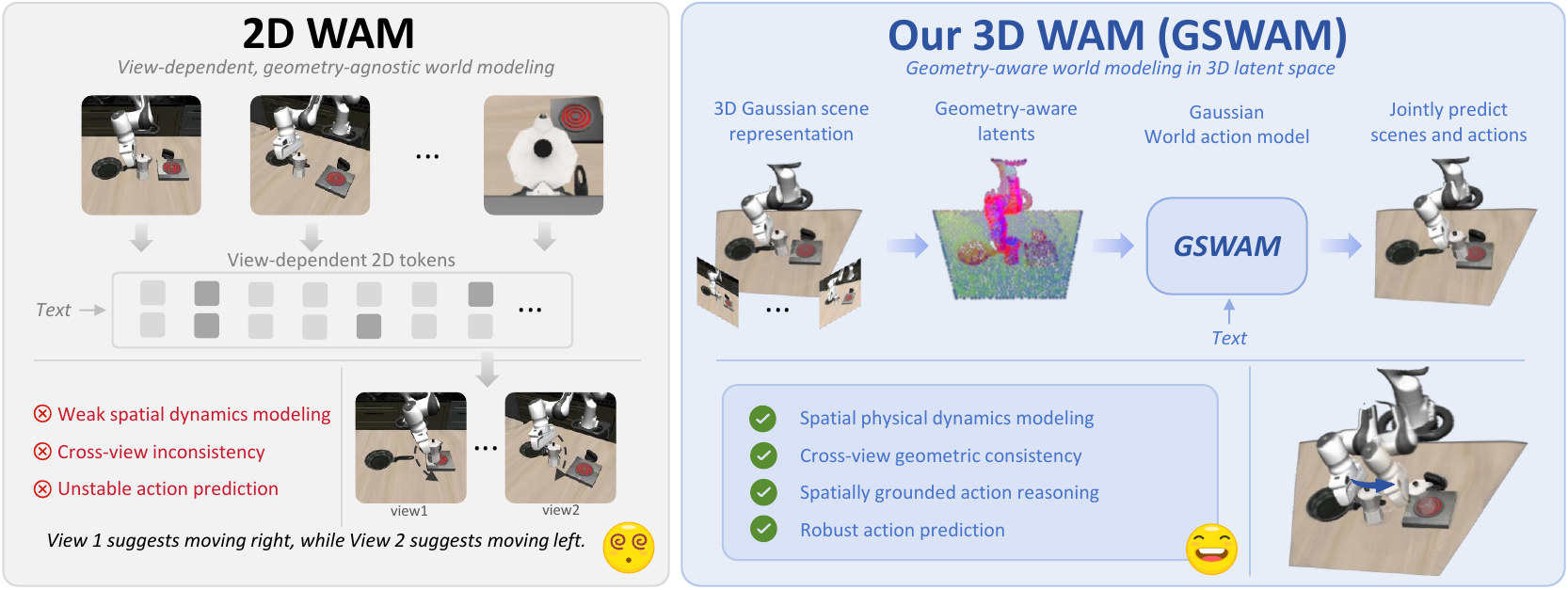}
    \caption{
    2D WAMs lack the ability to model spatial physical dynamics and suffer from cross-view geometric inconsistency, while GSWAM jointly models 3D scenes and actions in a 3D-anchored space, enabling geometrically consistent world modeling and spatially grounded action reasoning.
    } 
    \label{fig:top} 
\end{figure*}

Recent methods introduce spatial information through depth, multi-view observations, or reconstruction constraints, but still largely rely on 2D representations with 3D information as auxiliary conditioning~\cite{guo2026xwam}. Meanwhile, existing 3D world models can predict future 3D states~\cite{huang2026pointworld,huang2025particleformer,hou2025fvp}, but typically cannot directly generate robot actions, limiting the benefits of joint modeling in WAMs. We argue that the key bottleneck lies in 3D scene representation. Unlike images, which naturally have regular grid structures, most 3D scene representations are unordered and unstructured sets, making stable diffusion-based generation difficult. Voxels provide regular structure, but incur prohibitive computation and memory costs at high resolutions. More importantly, existing 3D variational autoencoders (VAEs) are mainly designed for object-level reconstruction~\cite{zhang2023shape2vecset,zeng2022lion,roessle2024l3dg,zhou2024diffgs}, and do not readily scale to multi-object robotic manipulation scenes. Consequently, many 3D world models have to directly process raw scene information~\cite{hou2025fvp}, which increases training difficulty and makes them hard to extend into unified WAMs.

3D Gaussian Splatting (3DGS)~\cite{kerbl20233dgaussians} offers a promising representation for 3D world action modeling. Compared with point clouds, 3DGS not only explicitly encodes spatial geometric attributes, but also enables high-quality multi-view rendering through differentiable rasterization. Since 3DGS is optimized under multi-view rendering supervision, its rendered representations naturally contain local correlations and structural priors. This makes it possible to learn compact and generative 3D latent representations, further enabling their use in diffusion-based generative modeling~\cite{zhou2024diffgs,lin2025diffsplat,roessle2024l3dg,duan2026navcrafter}.

To this end, as shown in Fig.~\ref{fig:top}, we propose GSWAM, a World Action Model based on 3D Gaussian Splatting, which jointly models 3D scene dynamics and robot actions within a unified generative framework. Given multi-view observations, we construct a structured multi-view Gaussian grid representation. Furthermore, we propose GSVAE and introduce a cross-view correspondence consistency constraint to compress the 3DGS scene into geometrically consistent 3D latent representations with spatial anchors. Building on this representation, we align actions to the 3D-anchored space, allowing GSWAM to generate future 3DGS latents and robot actions in a shared 3D-anchored space, and to explicitly model the joint distribution between 3D scene changes and robot actions. In addition, we design a 3D-anchor-based spatial transformer to model the spatial interactions between scene tokens and action tokens, enabling the model to more accurately capture the dependency between end-effector motions and local 3D scene changes. We adopt flow matching~\cite{lipman2023flow} as the training objective and introduce decoupled flow timesteps for scenes and actions to accommodate their different generative characteristics. This enables the model to support both joint future scene-action generation and action-conditioned future scene prediction, thereby learning not only how to generate actions, but also how actions affect and transform the environment.

Our main contributions are threefold. First, we introduce GSWAM, a 3D Gaussian Splatting-based World Action Model that jointly models spatial scene dynamics and robot actions within a unified generative framework. Second, we propose GSVAE, a 3DGS VAE for robotic manipulation scenes, which learns compact and geometrically consistent 3D-anchored latent representations. Third, we achieve scene-action alignment based on 3D spatial anchors, and model their joint distribution with a spatial transformer and decoupled flow timesteps. Experiments on simulated and real-world manipulation tasks demonstrate the effectiveness of GSWAM in both future scene prediction and action generation.


\section{Related Work}
\label{sec:relatedwork}

\paragraph{World Action Models.}
WAMs have recently become an important direction in robot learning. Existing WAMs generally follow two paradigms: hierarchical methods first predict future visual representations with video generative models and then infer actions using inverse dynamics or policy modules~\cite{du2023unipi,zhang2025gevrm,zhang2025gvftape,jang2025dreamgen,hu2025vpp,bharadhwaj2024gen2act,du2024video}, while unified methods jointly model future observations and actions under a shared training objective~\cite{ye2026dreamzero,zhu2025unifiedworldmodels,li2025uva,cen2025worldvla,guo2024pad,bi2025motus,won2025dual,zheng2025flare,cheang2024gr}. Compared with hierarchical approaches, unified WAMs can better capture the coupling between visual dynamics and actions and provide more direct supervision for end-to-end control. Recent works further explore multi-task learning within a single framework~\cite{bi2025motus,zhu2025unifiedworldmodels,li2025uva,cen2025worldvla}, promoting representation sharing and complementary supervision between dynamics modeling and action generation. However, most existing methods remain in 2D spaces, while WAMs that directly operate in 3D scene space remain underexplored. In contrast, GSWAM jointly predicts future scenes and robot actions in 3D space, enabling more explicit modeling of spatial physical dynamics.

\paragraph{3D World Models.}
3D world models provide robots with more direct spatial physical information than 2D videos by explicitly modeling geometric structures.
Existing methods include occupancy-based~\cite{zheng2023occworld,zhou2025hermes}, point-cloud-based~\cite{huang2026pointworld,zhi20253dflowaction,guo2025flowdreamer,huang2025particleformer,hou2025fvp,lin2025flowmamba,lee2025tracegen}, and 3DGS-based~\cite{lu2024manigaussian,chai2025gaf,lu2025gwm,liu2025dp4,barcellona2025dream,jiang2025gsworld} world models.
Compared with other representations, 3DGS provides both explicit geometric attributes and high-quality differentiable rendering, making it closer to the real 3D physical world in which robots interact.
However, GWM~\cite{lu2025gwm} directly feeds unordered 3DGS sets into a VAE for reconstruction, which makes it difficult to directly supervise Gaussian parameters and relies mainly on rendering supervision, leading to geometric inconsistency across viewpoints.
Meanwhile, existing 3D world models mainly focus on action-conditioned future prediction and cannot directly output robot actions within the same generative model~\cite{huang2026pointworld,hou2025fvp,lu2025gwm}.
In contrast, GSWAM flexibly supports both action-conditioned scene prediction and joint scene-action generation, thereby more directly modeling the joint distribution between 3D physical dynamics and actions.



\section{Method}
\label{sec:method}

\subsection{Problem Formulation and Framework Overview}

\paragraph{Problem Formulation.}

We consider the problem of 3D world action modeling for robotic manipulation. We denote the scene observation at time step $t$ as $o_t$, the robot action as $a_t$, the proprioceptive state as $q_t$, and the task instruction as $c$. Our goal is to learn a 3D Gaussian Splatting-based world action model that jointly models future 3D scenes and robot actions. To enable the model to capture spatial physical dynamics and not only generate actions but also understand how actions change the scene, we train GSWAM to support two generative tasks:
\begin{equation}
\pi_{\theta}^{\mathrm{WAM}}
\left(
o_{t+1:t+H}, a_{t:t+H-1}
\mid
o_{t}, c, q_t
\right).
\end{equation}
\begin{equation}
\pi_{\theta}^{\mathrm{WM}}
\left(
o_{t+1:t+H}
\mid
o_{t}, a_{t:t+H-1}, q_t
\right).
\end{equation}
The WAM objective encourages the model to learn the joint distribution between future scene evolution and robot actions, thereby coupling action prediction and world dynamics modeling within a unified framework.
We further introduce the action-conditioned WM objective, which requires the model to predict the future observation distribution under known actions and thus more directly learn the effects of actions on the 3D physical world.

\paragraph{Framework Overview.}

\begin{figure*}[t]
    \centering  
    \includegraphics[width=0.98\textwidth]{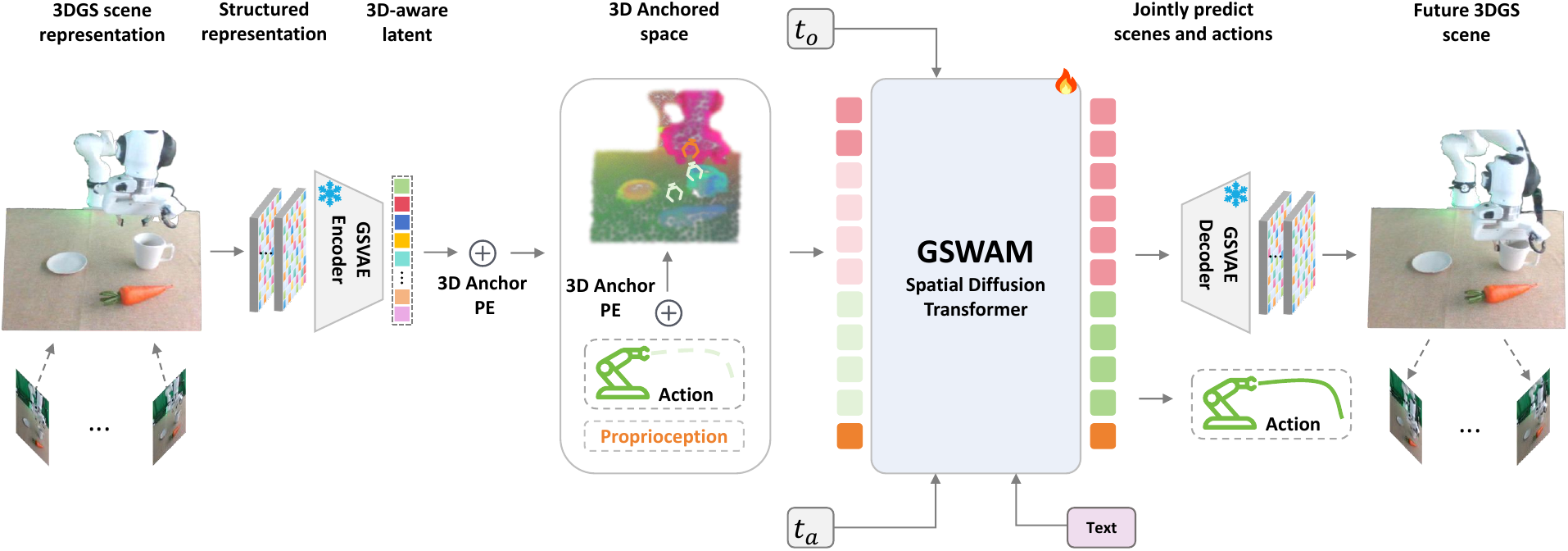}
    \caption{
        \textbf{Overview of GSWAM.} Given multi-view observations, we construct a structured 3DGS scene and compress it into geometrically consistent 3D-aware latents using GSVAE. Scene tokens and action tokens are then aligned in a unified 3D-anchored space, where a spatial diffusion transformer models their joint distribution with decoupled flow timesteps. The model jointly predicts future robot actions and future 3DGS scene latents, which are decoded into future 3D scenes for rendering and evaluation.
    }
    \label{fig:overview} 
\end{figure*}

We propose GSWAM, a World Action Model for 3DGS scenes, as shown in Fig.~\ref{fig:overview}.
Given multi-view observations, we first construct a structured multi-view Gaussian grid scene representation and encode it into 3D-aware latents with 3D anchors, as described in Sec.~\ref{sec:gsvae}.
We further align scenes and actions into a shared 3D space and jointly generate them within a unified generative framework.
The two modalities are assigned independent flow timesteps, enabling the model to flexibly switch between the WAM task and the action-conditioned WM task, as detailed in Sec.~\ref{sec:gswam}.


\subsection{Geometrically Consistent GSVAE.}
\label{sec:gsvae}

\paragraph{3D Gaussian Splatting.}
3DGS represents a scene as a set of Gaussian primitives
$\mathcal{G}=\{g_i\}_{i=1}^{N}$~\cite{kerbl20233dgaussians}. In this work, each primitive $g_i$ is parameterized by a
3D center $\mu_i\in\mathbb{R}^3$, scale $s_i\in\mathbb{R}^3$, quaternion
rotation $r_i\in\mathbb{R}^4$, opacity $\alpha_i\in\mathbb{R}$, and spherical-harmonic color coefficients $c_i\in\mathbb{R}^3$, resulting in a 14-dimensional representation. During
rendering, Gaussian primitives are projected onto the image plane, and pixel
colors are computed by depth-sorted alpha compositing:
\begin{equation}
    C(u) = \sum_i T_i(u)\alpha_i(u)c_i,
\end{equation}
where $T_i(u)$ is the accumulated transmittance and $\alpha_i(u)$ is the
effective opacity of the $i$-th Gaussian at pixel $u$.

\paragraph{GSVAE.}
Since raw 3DGS is an unordered and unstructured set of Gaussian primitives, it is difficult to directly feed it into a VAE for reconstruction. 
We observe that 3DGS exhibits image-like local continuity and correlations from rendering views. 
Therefore, we adopt a structured multi-view Gaussian grid representation for 3DGS, rather than modeling it as an unordered set of Gaussian primitives. 
Specifically, given observations from $V_{\mathrm{in}}$ views, instead of optimizing a set of Gaussians for each scene through rendering supervision, we construct structured Gaussian grids in a feed-forward manner for the $V_{\mathrm{in}}$ views, denoted as 
$\mathcal{X}\in\mathbb{R}^{V_{\mathrm{in}}\times H\times W\times 14}$, 
where each grid cell stores a complete Gaussian primitive in 3D space~\cite{smart2024splatt3r,ye2025noposplat,huang2025spfsplat}.
This representation preserves the local continuity and structural priors of image grids, while each Gaussian primitive still retains explicit 3D geometric attributes and can participate in novel-view rendering. 
We then compress it into a compact and geometrically consistent 3D latent representation using GSVAE.
Due to the large variations in spatial extent and Gaussian scales across different scenes, we first normalize each type of Gaussian parameter. Architecturally, GSVAE is initialized from a
pretrained image VAE~\cite{esser2024sd3} to reuse its representation prior.
We use two convolutional input branches to separately extract geometric and appearance features, which are then fused and fed into the encoder to obtain the latent grid $\mathcal{Z}\in\mathbb{R}^{V_{\mathrm{in}}\times H'\times W'\times C}$.
Each latent corresponds to a local patch in the input Gaussian grid. We define
its spatial anchor using the 3D centers of foreground Gaussian primitives within
the patch, yielding a set of 3D-anchored latents:
$
\mathcal{L} = \{(z^i, p^i)\}_{i=1}^{M},
$
where $z^i$ is the latent feature and $p^i$ is its spatial anchor.
During GSVAE training, we further introduce a cross-view correspondence consistency constraint to improve the geometric consistency of the learned representation~\cite{zhou2025latent}. If Gaussian grid cells from different views store Gaussian primitives with the same 3D center $\mu$ and have nearby spatial anchors, we treat them as
cross-view correspondences and encourage their latent features to be close in the latent space:
\begin{equation}
    \mathcal{L}_{\mathrm{corr}}
    =
    \sum_{i=1}^{N_{\mathrm{corr}}}
    \sum_{j \in \mathcal{N}(i)}
    \lambda_{ij}\left\| z_i - z_j \right\|_1 ,
\end{equation}
where $N_{\mathrm{corr}}$ is the number of sampled valid correspondences, $\mathcal{N}(i)$ denotes the set of cross-view corresponding latent features of the $i$-th point, and $\lambda_{ij}$ denotes the loss weight for each correspondence. Finally, the latent grid is fed into the decoder for reconstruction. We jointly compute the Gaussian grid reconstruction loss $\mathcal{L}_{\mathrm{grid}}$, cross-view correspondence consistency loss $\mathcal{L}_{\mathrm{corr}}$, image rendering loss $\mathcal{L}_{\mathrm{render}}$, and KL-divergence loss $\mathcal{L}_{\mathrm{KL}}$ over all target views:
\begin{equation}
    \mathcal{L}_{\mathrm{GSVAE}}
    =
     \mathcal{L}_{\mathrm{grid}}
    +
    \lambda_c \mathcal{L}_{\mathrm{corr}}
    +
    \lambda_r \mathcal{L}_{\mathrm{render}}
    +
    \lambda_{k} \mathcal{L}_{\mathrm{KL}} ,
\end{equation}
where we additionally include the rendering loss from novel views that are not used as input when computing $\mathcal{L}_{\mathrm{render}}$. Through joint
multi-view supervision, GSVAE learns compact, generative, and geometrically
consistent 3D-anchored latent representations. See Appendix~\ref{sec:appendix_gsvae} for details.

\subsection{3DGS World Action Model}
\label{sec:gswam}

After obtaining the 3D-anchored scene latents encoded by GSVAE, we further introduce GSWAM to jointly model scene dynamics and robot actions in 3D space.
To capture the spatial relationship between scenes and actions, we design a 3D-anchor-based spatial diffusion transformer, and use flow matching~\cite{lipman2023flow} to jointly model the velocity fields of future scene latents and robot actions, thereby modeling their joint distribution within a unified generative framework.
We associate each action token with a 3D anchor derived from the corresponding end-effector position, aligning action tokens with scene latent tokens in the same 3D space.
For both scene and action tokens, we inject 3D anchor positional encoding (PE) based on their corresponding 3D anchor positions. Then, we introduce 3D relative attention in the transformer to explicitly model spatial relationships between tokens.
Specifically, for any pair of tokens, their attention weight is determined not only by feature similarity, but also explicitly conditioned on the relative displacement between their 3D anchors.
This design enables the model to capture spatial relationships between tokens according to their true 3D positions, explicitly attend to scene regions near the action execution area, and model the spatial dependency between end-effector motion and local scene changes.

Since future scene latents and actions belong to different modalities, they exhibit substantial differences in data distributions and generation difficulty. To better model their
modality-specific characteristics and to flexibly support both WAM and WM
inference modes, we assign decoupled flow timesteps $t_o$ and $t_a$ to the two
modalities~\cite{bao2023unidiffuser,zhu2025unifiedworldmodels,bi2025motus}. Given $t_o,t_a\in[0,1]$, a clean future scene latent $z$, a clean
action sequence $a$, and Gaussian noises $\epsilon_o,\epsilon_a$, we construct
linear interpolation paths:
\begin{equation}
    z^{t_o} = t_o z + (1-t_o)\epsilon_o ,\ 
    a^{t_a} = t_a a + (1-t_a)\epsilon_a .
\end{equation}
The corresponding target velocity fields are defined as
$v_o = z - \epsilon_o$, $ v_a = a - \epsilon_a$.
Unlike UWM~\cite{zhu2025unifiedworldmodels}, which directly concatenates $t_o$ and $t_a$ to modulate
the entire token sequence, we use separate AdaLN branches for scene and action
tokens~\cite{peebles2023dit}. The modality-specific AdaLN branches provide each modality with its own
flow-state conditioning, allowing the model to better handle the distributional
differences and generation dynamics of 3DGS scene latents and robot actions.
This design also makes it possible to switch between different generation modes
at inference time by fixing one modality to its clean state.
Conditioned on historical scene latents, the language instruction, and the
robot proprioceptive state, GSWAM predicts the velocity fields of future scene
latents and actions:
\begin{equation}
    (\hat{v}_o,\hat{v}_a)
    =
    f_\theta
    \left(
    z^{t_o}, a^{t_a}, z_{t}, c, q_t, t_o, t_a
    \right).
\end{equation}

During training, we jointly optimize scene and action generation with the flow
matching objective:
\begin{equation}
    \mathcal{L}_{\mathrm{GSWAM}}
    =
    \mathbb{E}
    \left[
    \lambda_o \|v_o-\hat{v}_o\|_2^2
    +
    \lambda_a \|v_a-\hat{v}_a\|_2^2
    \right],
\end{equation}
where $\lambda_o$ and $\lambda_a$ balance the scene and action losses,
respectively.
Through 3D-anchored scene-action flow matching, GSWAM unifies high-quality 3D
scene generation and robot action generation within a single framework. During inference, the decoupled flow timesteps allow GSWAM to support
different generation modes. In the WAM setting, future scene latents and actions
are initialized from noise and jointly generated along their respective flow
trajectories. In the WM setting, the action sequence is provided as a known
condition. Therefore, we fix the action branch to the clean state by setting
$t_a=1$, and generate only the future scene latents. This enables GSWAM to learn
not only how to generate robot actions, but also how given actions affect the 3D environment.


\begin{table*}[t]
    \centering
    \caption{LIBERO simulation benchmark results. GSWAM achieves the best average performance across all task suites.}
    \scriptsize
    \renewcommand{\arraystretch}{1.0} 
    \setlength{\tabcolsep}{20pt}  

    \begin{tabular}{l|c|c|c|c|c}
        \toprule
        \multirow{1}{*}{\textbf{Method}} & \textbf{Spatial} & \textbf{Object} & \textbf{Goal} & \textbf{Long} & \textbf{Avg}. \\
        \midrule
        Diffusion Policy~\cite{chi2023diffusionpolicy} & 78.3 & 92.5 & 68.3 & 50.5 & 72.4 \\
        OpenVLA~\cite{kim2024openvla}          & 84.7 & 88.4 & 79.2 & 53.7 & 76.5 \\
        SpatialVLA~\cite{qu2025spatialvla}       & 88.2 & 89.9 & 78.6 & 55.5 & 78.1 \\
        UWM~\cite{zhu2025unifiedworldmodels}              & 86.2 & 87.6 & 76.0 & 59.4 & 77.3 \\
        WorldVLA~\cite{cen2025worldvla}         & 85.6 & 89.0 & 82.6 & 59.0 & 79.1 \\
        \textbf{GSWAM (ours)}   & \textbf{92.8} & \textbf{93.4} & \textbf{88.2} & \textbf{67.2} & \textbf{85.4} \\
        \bottomrule
    \end{tabular}
    \label{tab:libero_results}
\end{table*}

\begin{table*}[t]
    \centering
    \caption{Multi-task performance comparison on RLBench. We report the success rate on each task under single-view and multi-view settings.}
    \scriptsize
    \renewcommand{\arraystretch}{1.1}
    \setlength{\tabcolsep}{3pt}

    \resizebox{\textwidth}{!}{
    \begin{tabular}{l|c|c|c|c|c|c|c|c|c|c|c|c}
        \toprule
        \multirow{2}{*}{\textbf{Method}} 
        & \multirow{2}{*}{\textbf{View}} 
        & \multirow{2}{*}{\textbf{Avg.}} 
        & \textbf{Close} & \textbf{Open} & \textbf{Sweep to} & \textbf{Meat off} & \textbf{Turn} 
        & \textbf{Slide} & \textbf{Put in} & \textbf{Drag} & \textbf{Push} & \textbf{Stack} \\
        & & 
        & \textbf{Jar} & \textbf{Drawer} & \textbf{Dustpan} & \textbf{Grill} & \textbf{Tap} 
        & \textbf{Block} & \textbf{Drawer} & \textbf{Stick} & \textbf{Buttons} & \textbf{Blocks} \\
        \midrule
        PerAct~\cite{shridhar2022peract}       & Single-view & 20.4 & 18.7 & 54.7 & 0.0  & 40.0 & 38.7 & 18.7 & 2.7  & 5.3  & 18.7 & 6.7  \\
        GNFactor~\cite{ze2023gnfactor}     & Single-view & 31.7 & 25.3 & 76.0 & 28.0 & 57.3 & 50.7 & 20.0 & 0.0  & 37.3 & 18.7 & 4.0  \\
        ManiGaussian~\cite{lu2024manigaussian} & Single-view & 44.8 & 28.0 & 76.0 & 64.0 & 60.0 & 56.0 & 24.0 & 16.0 & 92.0 & 20.0 & 12.0 \\
        DP4~\cite{liu2025dp4}          & Single-view & 51.6 & 35.4 & \textbf{82.2} & \textbf{72.0} & 64.4 & 62.4 & 33.4 & 22.8 & \textbf{94.4} & 28.3 & 21.0 \\
        \textbf{GSWAM} 
                     & Single-view & \textbf{65.7} & \textbf{54.7} & 73.3 & 64.0 & \textbf{82.7} & \textbf{77.3} & \textbf{70.7} & \textbf{53.0} & 86.7 & \textbf{65.3} & \textbf{29.3} \\
        \midrule
        PerAct~\cite{shridhar2022peract}       & Multi-view  & 22.7 & 21.3 & 44.0 & 0.0  & 65.3 & 46.7 & 16.0 & 6.7  & 12.0 & 9.3  & 5.3  \\
        \textbf{GSWAM (ours)}
                     & Multi-view  & \textbf{74.3} & \textbf{60.0} & \textbf{77.3} & \textbf{69.3} & \textbf{88.0} & \textbf{85.3} & \textbf{74.7} & \textbf{62.7} & \textbf{92.0} & \textbf{90.7} & \textbf{42.7} \\
        \bottomrule
    \end{tabular}
    }
    \label{tab:rlbench_results}
\end{table*}

\begin{table*}[t]
    \centering
    \caption{Real-world manipulation results. We compare GSWAM with representative baselines on five real-world tasks to evaluate their performance in physical environments.}
    \scriptsize
    \renewcommand{\arraystretch}{1.0}
    \setlength{\tabcolsep}{13pt}

    \begin{tabular}{l|c|c|c|c|c|c}
        \toprule
        \multirow{2}{*}{\textbf{Method}} & \multirow{2}{*}{\textbf{Avg.}} 
        & \textbf{Cup to} & \textbf{Carrot to} & \textbf{Take out} & \textbf{Push} & \textbf{Stack} \\
        & & \textbf{Plate} & \textbf{Basket} & \textbf{from Basket} & \textbf{Blocks} & \textbf{Bowls} \\
        \midrule
        Diffusion Policy~\cite{chi2023diffusionpolicy}    
            & 37.2 & 44 & 52 & 24 & 38 & 28 \\
        UWM~\cite{zhu2025unifiedworldmodels}   
            & 50.8 & 56 & 62 & 40 & 46 & 50 \\
        \textbf{GSWAM (ours)} 
            & \textbf{61.6} & \textbf{70} & \textbf{68} & \textbf{52} & \textbf{62} & \textbf{56} \\
        \bottomrule
    \end{tabular}
    \label{tab:real_world_results}
\end{table*}

\section{Experiments}
\label{sec:result}

We systematically evaluate GSWAM on two simulated benchmarks, LIBERO~\cite{liu2023libero} and RLBench~\cite{james2020rlbench}, as well as in real-world robotic scenarios, and compare it with various representative baseline methods. The experiments are conducted from two perspectives: evaluating the policy performance of GSWAM on robotic manipulation tasks, and assessing its action-conditioned world modeling capability. Detailed experimental configurations and implementation details are provided in Appendix~\ref{sec:experimental_details}.




\subsection{Task Performance Evaluation}

\paragraph{LIBERO Results Analysis.}
As shown in Table~\ref{tab:libero_results}, GSWAM achieves the highest average success rate of \textbf{85.4\%} on the LIBERO benchmark.
Compared with VLA methods such as OpenVLA~\cite{kim2024openvla} and SpatialVLA~\cite{qu2025spatialvla}, GSWAM does not rely solely on the current visual observation to generate actions. Instead, it learns the relationship between actions and environment changes through future scene prediction, providing stronger dynamic understanding for language-conditioned manipulation.
Compared with 2D WAM methods such as WorldVLA~\cite{cen2025worldvla} and UWM~\cite{zhu2025unifiedworldmodels}, GSWAM jointly models scene dynamics and robot actions in an explicit 3D space.
By aligning scene tokens and action tokens in a 3D-anchored latent space, GSWAM can more directly capture the relationship between end-effector motion and local 3D scene changes.
As a result, GSWAM shows clear advantages on the \textit{Spatial}, \textit{Goal}, and \textit{Long} suites, which require stronger spatial reasoning, goal-state understanding, and long-horizon decision making.
These results validate the effectiveness of explicit 3D scene representation and scene-action joint modeling for improving robotic manipulation performance.



\paragraph{RLBench Results Analysis.}
Table~\ref{tab:rlbench_results} reports the results on RLBench.
GSWAM achieves average success rates of \textbf{65.7\%} and \textbf{74.3\%} under the single-view and multi-view settings, respectively, outperforming other methods in the corresponding settings.
Compared with explicit 3D manipulation methods such as PerAct~\cite{shridhar2022peract} and GNFactor~\cite{ze2023gnfactor}, GSWAM not only leverages 3D representations for action prediction, but also learns how actions affect the 3D environment through future scene modeling, thereby more fully capturing the relationship between scene dynamics and robot actions.
Although ManiGaussian~\cite{lu2024manigaussian} and DP4~\cite{liu2025dp4} also use 3DGS as the scene representation, they typically perform future scene prediction directly over raw Gaussian sets, which makes it difficult to fully exploit the benefits of joint scene-action modeling.
In contrast, GSWAM first compresses 3DGS into compact 3D-anchored latent representations with GSVAE, and then performs scene-action flow matching in the latent space.
As a result, GSWAM improves the average success rate by \textbf{20.9} and \textbf{14.1} percentage points over ManiGaussian~\cite{lu2024manigaussian} and DP4~\cite{liu2025dp4}, respectively.
This design avoids the training difficulty of directly modeling unordered Gaussian sets, while enabling direct supervision and stable generative modeling in the latent space.

\paragraph{Real-world Results Analysis.}
As shown in Table~\ref{tab:real_world_results}, GSWAM achieves an average success rate of \textbf{61.6\%} across five real-world robotic manipulation tasks, significantly outperforming Diffusion Policy~\cite{chi2023diffusionpolicy} and UWM~\cite{zhu2025unifiedworldmodels} by \textbf{24.4} and \textbf{10.8} percentage points, respectively.
More specifically, GSWAM achieves the best performance across all tasks, with particularly strong results on \textit{Cup to Plate} and \textit{Push Blocks}, which require modeling contact relationships, local spatial changes, and precise placement.
Compared with Diffusion Policy~\cite{chi2023diffusionpolicy}, which directly generates actions from observations, and UWM~\cite{zhu2025unifiedworldmodels}, which mainly models dynamics in 2D video space, GSWAM leverages explicit 3DGS scene representations and 3D-anchored scene-action modeling to more directly capture the relationship between end-effector motions and real 3D scene changes.
These real-world results further validate the spatial modeling capability and manipulation stability of GSWAM in physical environments.

\begin{table}[t]
    \centering
    \scriptsize
    \renewcommand{\arraystretch}{1.1}

    \makebox[\linewidth][c]{%
    \begin{minipage}[c]{0.62\linewidth}
        \centering
        \captionof{table}{World modeling evaluation on RLBench.}
        \label{tab:world_modeling_manigaussian}
        \setlength{\tabcolsep}{5pt}
        \resizebox{\linewidth}{!}{
        \begin{tabular}{l|cccc}
            \toprule
            \multirow{2}{*}{\textbf{Method}}
            & \multirow{2}{*}{\textbf{PSNR $\uparrow$}}
            & \multirow{2}{*}{\textbf{SSIM $\uparrow$}}
            & \multirow{2}{*}{\textbf{LPIPS $\downarrow$}}
            & \textbf{Depth L1}\\
            & & & &
            \textbf{(cm) $\downarrow$}\\
            \midrule
            ManiGaussian~\cite{lu2024manigaussian}
            & 16.24 & 0.52 & 0.65 & 7.09 \\
            \textbf{GSWAM (ours)}
            & \textbf{22.86} & \textbf{0.76} & \textbf{0.19}
            & \textbf{3.82} \\
            \bottomrule
        \end{tabular}
        }
    \end{minipage}
    \hspace{0.02\linewidth}
    \begin{minipage}[c]{0.36\linewidth}
        \centering
        \captionof{table}{Ablation studies on LIBERO.}
        \label{tab:ablation}
        \renewcommand{\arraystretch}{0.9}
        \setlength{\tabcolsep}{8pt}
        \resizebox{\linewidth}{!}{
        \begin{tabular}{l|c}
            \toprule
            \textbf{Variant} & \textbf{Avg.} \\
            \midrule
            w/o GSVAE corr. & 77.5 \\
            w/o 3D anchor PE, rel. attn. & 69.2 \\
            w/o rel. attn. & 76.4 \\
            w/o decoupled AdaLN & 82.6 \\
            \midrule
            \textbf{Ours} & \textbf{85.4} \\
            \bottomrule
        \end{tabular}
        }
    \end{minipage}
    }
\end{table}

\begin{figure*}[t]
    \centering  
    \includegraphics[width=0.98\textwidth]{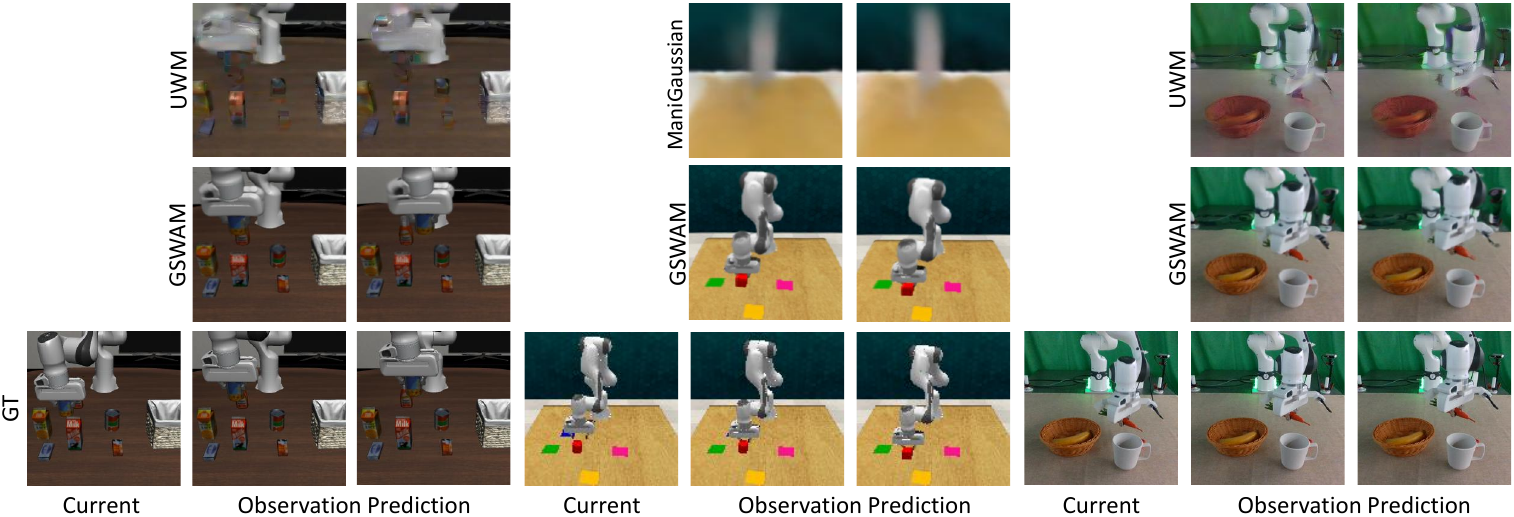}
    \caption{
        Qualitative comparison of action-conditioned future scene prediction. GSWAM produces predictions with higher visual fidelity and better geometric consistency with the ground truth.
    }
    \label{fig:world_modeling} 
\end{figure*}

\subsection{World Model Evaluation}

We evaluate the action-conditioned world modeling capability of GSWAM on LIBERO, RLBench, and real-world scenes to verify whether the model can learn how actions change the environment. Given the current scene observation and an action sequence, GSWAM predicts the future 3DGS scene, which is then rendered from the target viewpoint for evaluation. As shown in Fig.~\ref{fig:world_modeling}, the future frames generated by GSWAM show higher fidelity to the ground truth and exhibit better geometric consistency. Compared with UWM~\cite{zhu2025unifiedworldmodels}, which predicts future frames in a 2D latent space, GSWAM generates future 3DGS scenes in a 3D latent space, thereby better preserving the underlying 3D structure. Compared with ManiGaussian~\cite{lu2024manigaussian}, which directly models raw Gaussian primitives, GSWAM compresses 3DGS into a latent space with GSVAE and performs flow matching in this space, avoiding the modeling difficulty caused by unordered Gaussian sets and leading to more stable generation. 
Furthermore, as shown in Fig.~\ref{fig:worldmodel_novel}, we visualize novel-view renderings of the future 3DGS scenes generated by GSWAM. Quantitative results further support this observation. As shown in Tables~\ref{tab:world_modeling_manigaussian} and~\ref{tab:world_modeling_uwm}, GSWAM achieves better performance than other methods across multiple scenarios. These results indicate that GSWAM can more effectively model the effects of actions on the 3D environment and generate future scenes with better geometric consistency.

Beyond visual fidelity, we further evaluate the geometric accuracy
of predicted future 3DGS scenes on RLBench using Depth L1.
Specifically, we compare the depth maps rendered from predicted
future scenes with ground-truth depth maps at the input viewpoints.
As shown in Table~\ref{tab:world_modeling_manigaussian},
GSWAM reduces Depth L1 from 7.09\,cm to 3.82\,cm compared
with ManiGaussian, demonstrating more accurate 3D geometry
prediction alongside improved rendering quality.

\subsection{Ablation Studies}

We conduct ablation studies on LIBERO to evaluate the key components of GSWAM, including removing the GSVAE cross-view consistency constraint, removing 3D anchor PE, removing 3D relative attention, and removing decoupled AdaLN. In the variant without 3D anchor PE, scene tokens only use grid-based positional encodings, action tokens do not use spatial positional encodings, and standard attention is adopted. In the variant without decoupled AdaLN, scene and action tokens share the same AdaLN modulation.

As shown in Table~\ref{tab:ablation}, the results show that the full model significantly outperforms all ablated variants, validating the effectiveness of each component for joint scene-action modeling. Removing 3D anchor PE and 3D relative attention leads to the most significant performance degradation, indicating that the model struggles to align actions with local scene changes in real 3D space. Removing 3D relative attention substantially reduces the success rate, demonstrating that explicitly modeling the 3D relative positions between tokens is crucial for spatial interaction reasoning. Removing the VAE cross-view consistency constraint also leads to a performance drop, suggesting that geometrically consistent 3D latent representations are beneficial for subsequent scene-action modeling. Finally, the ablation without decoupled AdaLN shows that modality-specific modulation better accommodates the different generative dynamics of scene latents and actions.
We further investigate the effects of joint scene--action training,
observation modalities, and pretraining in Appendix~\ref{app:additional_ablation}.
The results show that joint training improves manipulation performance,
while GSWAM remains competitive under single-view RGB input and
without action-free pretraining.


\section{Conclusion}
\label{sec:conclusion}
This paper presents GSWAM, a unified world action model based on 3D Gaussian Splatting, for jointly modeling scene dynamics and robot actions in 3D space. By compressing 3DGS scenes into geometrically consistent 3D-anchored latent representations and performing joint scene-action generation within a unified anchored space, GSWAM can more effectively capture the relationship between robot actions and changes in the 3D environment. Extensive experiments in both simulated and real-world robotic manipulation settings demonstrate that GSWAM outperforms representative existing methods in action generation and future scene prediction, validating the effectiveness of 3D scene representations for world action modeling.

\section{Limitations}


Despite its effectiveness, GSWAM still has several limitations. First, similar to other 3D methods, it requires camera calibration when using multi-view RGB-D inputs. Second, the quality of the generated 3DGS scenes is limited by the performance of the feed-forward reconstruction model. In fine-grained manipulation scenarios, additional depth information and camera extrinsic alignment are still needed to improve geometric accuracy. Moreover, GSWAM may be affected by large-scale dynamic scene changes. Future work will further extend GSWAM to dynamic scenes to better handle more complex environmental interactions.


\acknowledgments{This work was supported by National Natural Science Foundation of China 62673160, Shenzhen Fundamental Research ZDCY20250901095402003, Guangdong Provincial Natural Science Foundation 2026A1515011727 and the Open Fund of Innovation Center for Control Actuators.}


\bibliography{main}  

\clearpage

\appendix

\setlength{\textfloatsep}{10pt}   

\setlength{\floatsep}{10pt}       

\section{Model Details}

\subsection{Structured Multi-view Gaussian Grid Construction}
Since raw 3DGS is typically represented as an unordered and unstructured set of Gaussian primitives, directly feeding it into a VAE for compression and reconstruction is challenging. 
To this end, we adopt a structured multi-view Gaussian grid as the organized representation of 3DGS, which preserves explicit 3D Gaussian attributes while providing image-grid-like local continuity and spatial structural priors.

Specifically, given observations from $V_{\mathrm{in}}$ input views, we do not optimize an unordered set of Gaussians for each scene through rendering supervision. 
Instead, we adopt a feed-forward 3DGS reconstruction model~\cite{smart2024splatt3r} to directly predict structured multi-view Gaussian grids. 
Splatt3R is a feed-forward Gaussian Splatting reconstruction method that directly predicts pixel-aligned 3D Gaussian primitives from uncalibrated input images for 3D scene reconstruction and novel-view synthesis. 
For the $v$-th view, the model outputs a Gaussian parameter grid of size $H \times W$, where each grid cell stores a complete Gaussian primitive in the world coordinate system. 
Therefore, the multi-view Gaussian grid is denoted as 
$\mathcal{X}\in\mathbb{R}^{V_{\mathrm{in}}\times H\times W\times 14}$.
Compared with optimizing a Gaussian scene through rendering supervision, the feed-forward reconstruction model significantly improves reconstruction efficiency, requiring only about $65$ ms for a single reconstruction at a resolution of $256\times256$. 
Although the original Splatt3R does not require depth information or camera calibration, in robotic manipulation scenarios, we further leverage camera depth, intrinsics, and extrinsics to spatially align the Gaussian grids predicted from different views, so as to meet the requirement of high-precision geometric modeling.

\subsection{GSVAE Architecture}
\label{sec:appendix_gsvae} 

\begin{figure*}[h]
    \centering  
    \includegraphics[width=0.98\textwidth]{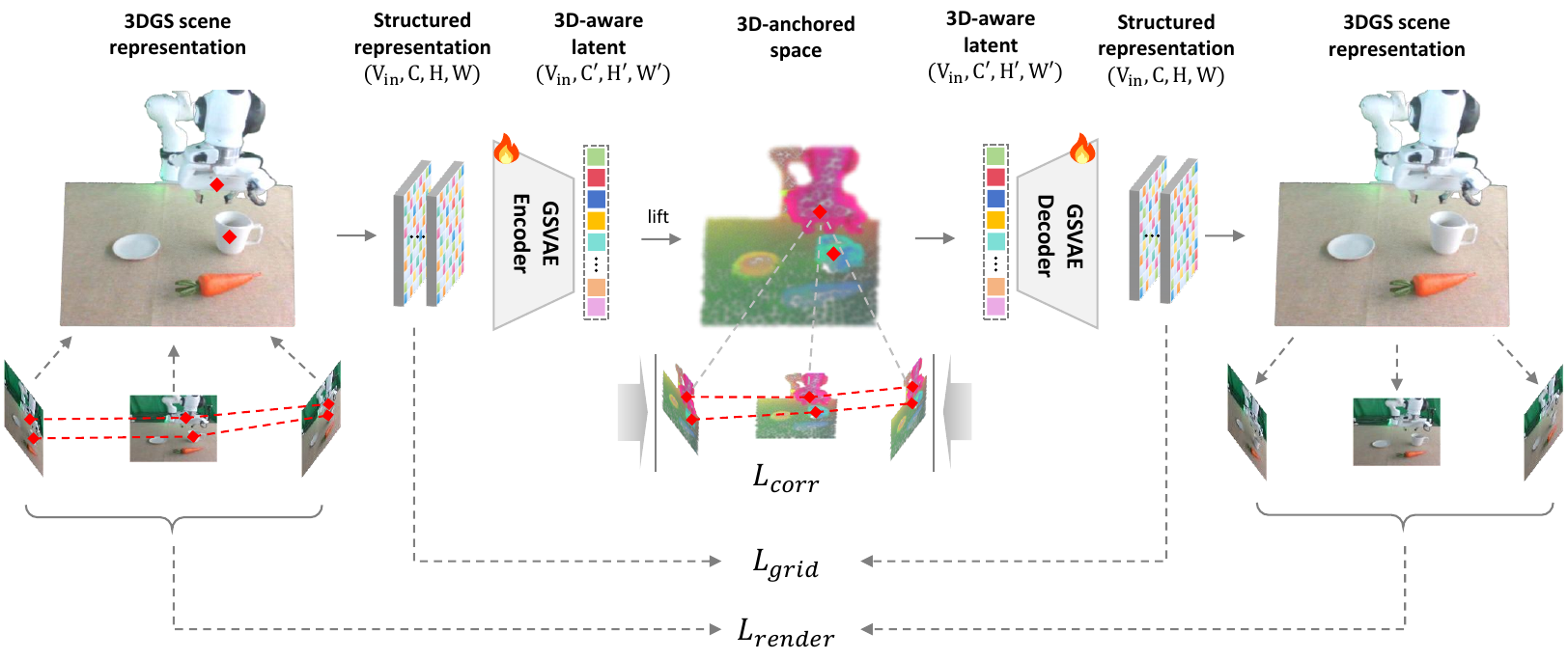}
    \caption{Training architecture of GSVAE. We introduce a cross-view consistency constraint to encourage corresponding points to be close in the latent space, thereby improving geometric consistency.
    }
    \label{fig:gsvae} 
\end{figure*}

The training architecture of GSVAE is illustrated in Fig.~\ref{fig:gsvae}. 
GSVAE is initialized from SD3 VAE~\cite{esser2024sd3}. 
When feeding the Gaussian grid into the encoder, we use two separate convolutional input branches to extract geometric features from the Gaussian centers $\mu$ and appearance-related features from the remaining attributes, respectively. 
The two feature streams are then fused and passed into the encoder. 
At the decoder output, we expand the convolutional output to $14$ channels to match the dimensionality of the Gaussian grid.
Before feeding the Gaussian grids into GSVAE, we normalize different Gaussian attributes separately and map them to the range of $[-1,1]$.
For the Gaussian center $\mu$, we translate and scale it according to the scene-specific center and scale, normalizing it into a unified coordinate range. 
For the scale $s$, we normalize it according to a predefined numerical range. 
The opacity $\alpha$ and color $c$ can be naturally shifted and scaled to $[-1,1]$. 
For the quaternion rotation $r$, we keep its unit-norm representation.

During GSVAE training, we use $V_{\mathrm{in}}$ input views and additionally sample $V_{\mathrm{novel}}$ novel views that are not used as inputs as target views. For the input Gaussian grid $\mathcal{X}\in\mathbb{R}^{V_{\mathrm{in}}\times H\times W\times 14}$, we compute the Gaussian grid reconstruction loss with a weighted MSE over different Gaussian parameter dimensions:
\begin{equation}
\mathcal{L}_{\mathrm{grid}}
=
\frac{1}{V_{\mathrm{in}}}
\sum_{v \in \mathcal{V}_{\mathrm{in}}}
\mathcal{L}_{\mathrm{MSE}}^{w}
(
\hat{X}^{v}, X^{v}
),
\end{equation}
where $\hat{X}^{v}$ and $X^{v}$ denote the reconstructed Gaussian grid and the input Gaussian grid of the $v$-th input view, respectively. $\mathcal{L}_{\mathrm{MSE}}^{w}$ denotes the MSE loss weighted over different Gaussian parameter dimensions.
For the input views, we further introduce a cross-view correspondence consistency constraint to enhance the multi-view geometric consistency of the latent representations. 
Specifically, if two grid cells from two Gaussian grids store Gaussian primitives with the same geometric position $\mu$, and the patch-level latent features corresponding to their patches are denoted as $z_i$ and $z_j$, respectively, we further check their spatial anchors. If the distance between the 3D anchors $p_i$ and $p_j$ of these two latents is smaller than a fixed threshold, we regard the two grid cells as cross-view correspondences. We then introduce a cross-view correspondence consistency constraint to encourage $z_i$ and $z_j$ to be close in the latent space:
\[
\mathcal{L}_{\mathrm{corr}}
=
\sum_{i=1}^{N_{\mathrm{corr}}}
\sum_{j\in\mathcal{N}(i)}
\lambda_{ij}
\left\| z_i - z_j \right\|_1 ,
\]
where $\lambda_{ij}$ denotes the loss weight for each correspondence, which is determined by the spatial distance between the two latent anchors and the Absolute Pose Error (APE)~\cite{zhou2025latent} of the corresponding camera poses.

For the image rendering loss, we render the reconstructed 3DGS from both the input views and the sampled novel views, and compute the MSE loss and LPIPS loss against the corresponding ground-truth images:
\begin{equation}
\begin{gathered}
\mathcal{L}_{\mathrm{render}}
=
\frac{1}{V_{\mathrm{render}}}
\sum_{v \in \mathcal{V}_{\mathrm{render}}}
\left[
\mathcal{L}_{\mathrm{MSE}}
\left(
M^{v}\odot \hat{I}^{v},
M^{v}\odot I_{\mathrm{gt}}^{v}
\right)
\right. \\
\left.
+
\lambda_{\mathrm{LPIPS}}
\mathcal{L}_{\mathrm{LPIPS}}
\left(
M^{v}\odot \hat{I}^{v},
M^{v}\odot I_{\mathrm{gt}}^{v}
\right)
\right].
\end{gathered}
\end{equation}
where $V_{\mathrm{render}} = V_{\mathrm{in}} + V_{\mathrm{novel}}$, $\hat{I}^{v}$ denotes the image rendered from the reconstructed 3DGS under view $v$, and $I_{\mathrm{gt}}^{v}$ denotes the corresponding ground-truth image. $M^{v}$ denotes the visible-region mask under view $v$, which avoids computing the loss over invisible regions. $\lambda_{\mathrm{LPIPS}}$ is the weight of the LPIPS loss.

\subsection{GSWAM Architecture}

GSWAM adopts a Diffusion Transformer~\cite{peebles2023dit} architecture to jointly model future scene latents and robot actions within a unified generative framework. Given the current scene latents, noisy future scene latents, noisy action sequences, and robot proprioceptive states, we first map each modality into token sequences using separate encoders. For scene tokens, we consistently use the 3D anchors associated with the current scene latents to construct spatial positional encoding. For action tokens, we represent actions using the absolute end-effector poses and construct spatial positional encoding from the 3D position components of the noisy actions. The robot proprioceptive tokens are also embedded using the current 3D end-effector position and are treated as part of the action-related token sequence.

After tokenization, we concatenate the scene tokens, action tokens, and proprioceptive tokens, and feed them into the diffusion transformer. To explicitly model the 3D spatial relationships among different tokens, we adopt a 3D relative-position-based attention over the entire token sequence. Specifically, the attention weights are determined not only by the feature similarity between tokens, but also by the relative 3D displacement between their token anchors. We apply rotary positional encoding (RoPE)~\cite{su2024roformer} to the query and key features according to their corresponding 3D anchors. The attention score between the $i$-th token and the $j$-th token can be written as:
\begin{equation}
    A_{ij}
    =
    \frac{
    q_i^{\top} R(p_j - p_i) k_j
    }{\sqrt{d}},
\end{equation}
where $q_i$ and $k_j$ denote the query feature of the $i$-th token and the key feature of the $j$-th token, respectively. $p_i$ and $p_j$ are their corresponding 3D anchors, and $d$ is the attention dimension. $R(p_j - p_i)$ denotes the RoPE rotation matrix parameterized by the relative 3D displacement between the two anchors.

For language conditioning, we encode the task instruction using a T5 encoder~\cite{raffel2020exploring} and inject the language features into the transformer through cross-attention. Furthermore,  we use separate flow timesteps and AdaLN modulation for scene tokens and action tokens. Specifically, scene tokens are modulated by the scene-side flow timestep, while action and proprioceptive tokens are modulated by the action-side flow timestep.

\section{Experimental Details}
\label{sec:experimental_details}

\subsection{Benchmark Overview}

\begin{figure*}[h]
    \centering
    \includegraphics[width=0.90\linewidth]{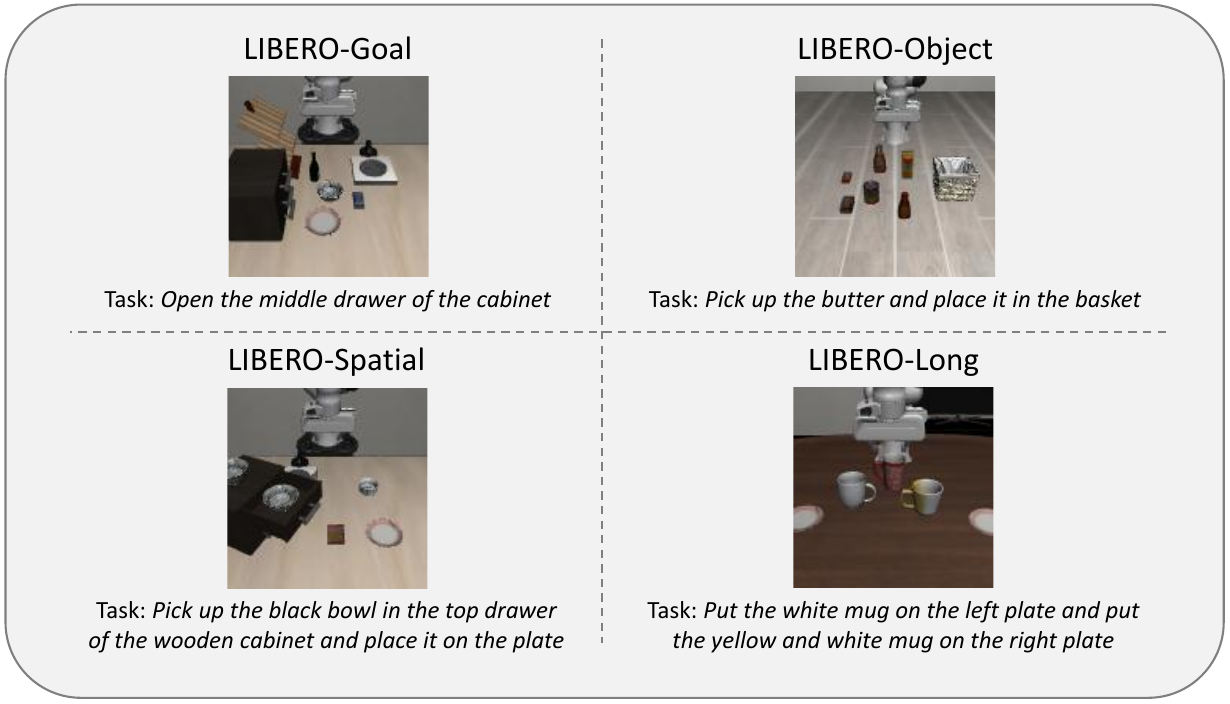}
    \caption{
    Overview of the LIBERO benchmark. LIBERO contains multiple language-conditioned manipulation task suites with diverse object layouts, goal conditions, and long-horizon instructions, providing a comprehensive evaluation of robotic manipulation policies.
    }
    \label{fig:libero_overview}
\end{figure*}

\paragraph{LIBERO.}
LIBERO~\cite{liu2023libero} is a simulation benchmark for language-conditioned robotic manipulation, designed to evaluate robotic policies in terms of multi-task manipulation, language instruction understanding, knowledge transfer, spatial relationship reasoning, and long-horizon task execution. As shown in Fig.~\ref{fig:libero_overview}, LIBERO consists of multiple task suites, including LIBERO-Spatial, LIBERO-Object, LIBERO-Goal, and LIBERO-Long, which evaluate the model's generalization ability under variations in spatial relations, object configurations, goal specifications, and long-horizon task structures, respectively. In addition, LIBERO provides LIBERO-90 as a larger-scale pretraining task set, while LIBERO-10/LIBERO-Long is commonly used for downstream task evaluation. Each suite contains 10 tasks, and LIBERO provides 50 high-quality demonstration trajectories for each task. In this work, we use three external camera views and one wrist-mounted camera view as input, where the external views correspond to the front, left, and right views. We follow the commonly used LIBERO evaluation protocol in existing VLA and WAM methods. Specifically, we evaluate 50 rollouts for each task and report the average success rate of each task suite as the performance metric for the corresponding task category.

\paragraph{RLBench.}
RLBench~\cite{james2020rlbench} is a widely used simulation benchmark for vision-based robotic manipulation. It contains a large collection of tabletop manipulation tasks and is designed to evaluate visual understanding, spatial reasoning, and continuous control in complex 3D environments. Compared with LIBERO, which mainly focuses on language-conditioned multi-task generalization, RLBench tasks typically involve more fine-grained geometric structures and object interaction processes, making it suitable for evaluating the 3D spatial manipulation capability of robotic models.
In this work, we adopt the 10-task RLBench evaluation setting used by GNFactor~\cite{ze2023gnfactor}, as shown in Table~\ref{tab:rlbench_tasks}. Specifically, we evaluate on ten tasks: Close Jar, Open Drawer, Sweep to Dustpan, Meat off Grill, Turn Tap, Slide Block, Put in Drawer, Drag Stick, Push Buttons, and Stack Blocks. We report results under both single-view and multi-view settings. In the multi-view setting, we use four commonly adopted RGB-D camera views in RLBench, including the front, left shoulder, right shoulder, and wrist views. Each task contains at least two variations, covering 166 task variations in total. Following GNFactor, we evaluate 25 episodes for each checkpoint on the 10 tasks across 3 random seeds, and report the success rates of the final checkpoints. For GSWAM, the 10-task RLBench evaluation directly validates the effectiveness of 3DGS scene representations and 3D-anchored scene-action modeling for fine-grained robotic manipulation tasks.

\begin{table*}[h]
    \centering
    \caption{Language-conditioned tasks in RLBench.}
    \scriptsize
    \renewcommand{\arraystretch}{1.1}
    \setlength{\tabcolsep}{8pt}

    \begin{tabular}{l|c|c|l}
        \toprule
        \textbf{Task} & \textbf{Variation Type} & \textbf{\# Variations} & \textbf{Language Template} \\
        \midrule
        Close Jar        & color        & 20 & ``close the -- jar'' \\
        Open Drawer      & placement    & 3  & ``open the -- drawer'' \\
        Sweep to Dustpan & size         & 2  & ``sweep dirt to the -- dustpan'' \\
        Meat off Grill   & category     & 2  & ``take the -- off the grill'' \\
        Turn Tap         & placement    & 2  & ``turn -- tap'' \\
        Slide Block      & color        & 4  & ``slide the block to -- target'' \\
        Put in Drawer    & placement    & 3  & ``put the item in the -- drawer'' \\
        Drag Stick       & color        & 20 & ``use the stick to drag the cube onto the -- -- target'' \\
        Push Buttons     & color        & 50 & ``push the -- button, [then the -- button]'' \\
        Stack Blocks     & color, count & 60 & ``stack -- -- blocks'' \\
        \bottomrule
    \end{tabular}
    \label{tab:rlbench_tasks}
\end{table*}

\paragraph{Real-world.}
To further validate the effectiveness and generalization ability of GSWAM in real physical environments, we conduct manipulation experiments on a real-world robotic platform. We build the experimental platform using a Franka robot arm and Intel RealSense D435i cameras, and the robot is required to generate continuous control actions based on visual observations and task instructions to accomplish the corresponding manipulation goals in real-world scenes. 
In the real-world experiments, we use three external RGB-D camera views as visual inputs to obtain more complete scene observations and support 3DGS scene reconstruction. We design five representative real-world manipulation tasks and provide 50 high-quality demonstration trajectories for each task, including:
\begin{enumerate}
    \item \textbf{Place cup on plate:} The robot grasps a cup from the table and places it stably onto a plate. The rollout is considered successful if the cup remains on the plate at the end of execution.

    \item \textbf{Place carrot in basket:} The robot picks up a carrot and places it inside a basket. The rollout is considered successful if the carrot is fully placed inside the basket.

    \item \textbf{Take carrot and banana out of basket:} The robot takes a banana and a carrot out of the basket sequentially and places them on the table. The rollout is considered successful if both objects are removed from the basket and remain on the table.

    \item \textbf{Push block to pile:} The robot pushes a block toward a block pile. The rollout is considered successful if the block reaches the target pile region.

    \item \textbf{Stack bowls:} The robot grasps one bowl and stacks it onto another bowl. The rollout is considered successful if the bowls remain stably stacked at the end of execution.
\end{enumerate}
These tasks cover common robotic manipulation skills such as grasping, placing, taking out, pushing, and stacking, while involving different types of object interactions and spatial relationship modeling. Specifically, the first two tasks mainly evaluate the model's ability to grasp target objects and place them into target regions. The taking-out task requires the model to understand the spatial relationship between objects and the container. The block-pushing task involves contact-rich manipulation and local scene dynamics modeling, while the bowl-stacking task places higher demands on precise placement and stable control. For each real-world task, we evaluate 50 sequences under different initial object configurations, and report the success rate of each task as well as the average success rate across all real-world tasks.

\subsection{Baselines}

\begin{table}[h]
\centering
\caption{Comparison settings of baselines on real-world, RLBench, and LIBERO benchmarks. Source distinguishes our reruns from cited results.}
\label{tab:baseline_settings}
\resizebox{\textwidth}{!}{
\begin{tabular}{@{}llllll@{}}
\hline
Method & Views & Input & Calib. & Pretraining & Source \\
\hline
\multicolumn{6}{@{}l}{\textit{Real-world}} \\
DP & 3 External & RGB & No & No & Rerun \\
UWM & 3 External & RGB & No & DROID-30k & Rerun \\
GSWAM & 3 External & RGB-D & Yes & DROID-30k & Ours \\
\hline
\multicolumn{6}{@{}l}{\textit{RLBench}} \\
PerAct & 1 External & RGB-D & Yes & No & Cited \\
GNFactor & 1 External & RGB-D & Yes & No & Cited \\
ManiGaussian & 1 External & RGB-D & Yes & No & Cited \\
DP4 & 1 External & RGB-D & Yes & No & Cited \\
GSWAM-S & 1 External & RGB-D & Yes & DROID-30k & Ours \\
PerAct & 3 External + 1 Wrist & RGB-D & Yes & No & Cited \\
GSWAM-M & 3 External + 1 Wrist & RGB-D & Yes & DROID-30k & Ours \\
\hline
\multicolumn{6}{@{}l}{\textit{LIBERO}} \\
DP & 1 External & RGB & No & No & Cited \\
OpenVLA & 1 External & RGB & No & Prismatic-7B; OXE-970k & Cited \\
SpatialVLA & 1 External & RGB & Yes & PaliGemma2-3B; OXE+RH20T-1.1M & Cited \\
WorldVLA & 1 External & RGB & No & Chameleon-7B & Cited \\
GSWAM-S & 1 External & RGB-D & Yes & DROID-30k & Ours \\
UWM & 3 External + 1 Wrist & RGB & No & DROID-30k & Rerun \\
GSWAM-M & 3 External + 1 Wrist & RGB-D & Yes & DROID-30k & Ours \\
\hline
\end{tabular}
}
\end{table}

To comprehensively evaluate the effectiveness of GSWAM, we compare it with a set of representative baseline methods. Specifically, in the LIBERO experiments, we mainly compare with policy learning methods that directly generate actions from visual observations, including Diffusion Policy~\cite{chi2023diffusionpolicy}, OpenVLA~\cite{kim2024openvla}, and SpatialVLA~\cite{qu2025spatialvla}, as well as recent world-action-model methods, including UWM~\cite{zhu2025unifiedworldmodels} and WorldVLA~\cite{cen2025worldvla}. In the RLBench experiments, we further include methods that explicitly leverage 3D representations for robotic manipulation, including PerAct~\cite{shridhar2022peract}, GNFactor~\cite{ze2023gnfactor}, ManiGaussian~\cite{lu2024manigaussian}, and DP4~\cite{liu2025dp4}. 
Diffusion Policy is a diffusion-based continuous action generation policy, while OpenVLA and SpatialVLA are vision-language-action models, with SpatialVLA further incorporating spatial representations to enhance spatial understanding. UWM and WorldVLA are the most closely related 2D world-action-model baselines, which jointly model visual dynamics and action generation within a unified framework, but mainly perform world modeling in 2D image or video spaces. PerAct and GNFactor model 3D scenes using voxel representations and neural feature fields, respectively, for language-conditioned 3D manipulation. ManiGaussian and DP4 also leverage 3D Gaussian Splatting for robotic manipulation. However, their 3DGS modules mainly serve as dynamic scene representations or auxiliary world-modeling supervision for policy learning: ManiGaussian mines scene dynamics via future scene reconstruction and uses Gaussian embeddings for action prediction, while DP4 employs a dynamic Gaussian world model to provide 3D spatial and 4D spatiotemporal supervision for diffusion-policy learning. In contrast, GSWAM further compresses 3DGS into geometrically consistent 3D-anchored latents and jointly models future scene dynamics and robot actions within a unified generative framework.

\paragraph{Comparison Protocol.}
Table~\ref{tab:baseline_settings} summarizes the observation and
pretraining settings of the compared methods. The suffixes -S and -M
denote single-view and multi-view settings, respectively.
We follow the native input modalities of each baseline, rather than
modifying 2D methods to consume depth. Our rerun baselines use the
same downstream demonstrations as GSWAM, while other results follow
their original evaluation protocols. All GSWAM variants additionally
use a GSVAE trained on ScanNet++; DROID-30k denotes action-free
GSWAM pretraining.

\subsection{World Model Details}

We evaluate the generation quality of the action-conditioned world model on LIBERO, RLBench, and real-world scenes, with the results reported in Tables~\ref{tab:world_modeling_manigaussian} and~\ref{tab:world_modeling_uwm}. 
Specifically, when evaluating world modeling performance, we sample unseen action trajectories from the validation set and use these action sequences as conditions, allowing the model to predict future scene states based on the current observation. 
The predicted 3DGS scenes are then rendered to the corresponding observation views and compared with the ground-truth future frames to compute generation quality and reconstruction accuracy metrics. 
For other baselines, since the temporal offsets between the input frame and the predicted future frame may differ, we align the future frames according to their respective input settings. 
We use PSNR, SSIM~\cite{wang2004ssim}, and LPIPS~\cite{zhang2018lpips} as evaluation metrics, where PSNR measures pixel-level reconstruction accuracy, SSIM evaluates structural similarity, and LPIPS measures perceptual differences.

\begin{table*}[h]
    \centering
    \caption{Future scene rendering quality on LIBERO and real-world tasks.}
    \scriptsize
    \renewcommand{\arraystretch}{1.0}
    \setlength{\tabcolsep}{13pt}

    \begin{tabular}{l|ccc|ccc}
        \toprule
        \multirow{2}{*}[-0.4ex]{\textbf{Method}}
        & \multicolumn{3}{c|}{\textbf{LIBERO}} 
        & \multicolumn{3}{c}{\textbf{Real World}} \\
        \cmidrule(lr){2-4} \cmidrule(lr){5-7}
        & \textbf{PSNR $\uparrow$} & \textbf{SSIM $\uparrow$} & \textbf{LPIPS $\downarrow$} 
        & \textbf{PSNR $\uparrow$} & \textbf{SSIM $\uparrow$} & \textbf{LPIPS $\downarrow$} \\
        \midrule
        UWM~\cite{zhu2025unifiedworldmodels}   & 19.41 & 0.72 & 0.35 & 17.93 & 0.52 & \textbf{0.34} \\
        \textbf{GSWAM (ours)} & \textbf{21.72} & \textbf{0.81} & \textbf{0.15} 
            & \textbf{21.39} & \textbf{0.68} & 0.36 \\
        \bottomrule
    \end{tabular}
    \label{tab:world_modeling_uwm}
\end{table*}

\subsection{Training Details}

\paragraph{GSVAE.}
We first train the GSVAE on the ScanNet++~\cite{yeshwanthliu2023scannetpp} dataset, enabling the latent map to learn multi-view geometric structures and cross-view consistency in real indoor scenes. ScanNet++ is a large-scale real-world indoor scene dataset containing over 1000 indoor scenes, and provides ground-truth (GT) depth from high-precision laser scans. Therefore, it provides reliable geometric information for 3DGS reconstruction and multi-view rendering supervision. We then further train the GSVAE on robotic manipulation datasets, including LIBERO, RLBench, Franka real-world data, and DROID~\cite{khazatsky2024droid}, to adapt the model to manipulation scenarios.
For these datasets, we construct training samples containing $(V_{\mathrm{in}}, V_{\mathrm{novel}})$, where $V_{\mathrm{in}}$ input views are used to reconstruct the Gaussian scene, and the additionally sampled $V_{\mathrm{novel}}$ novel views are used for novel-view rendering supervision. 
When training on the ScanNet++ dataset, we set $V_{\mathrm{in}}=4$ and $V_{\mathrm{novel}}=3$. 
When training on robotic manipulation datasets, we use the corresponding observation views as $V_{\mathrm{in}}$ and set $V_{\mathrm{novel}}=3$.
Since DROID does not provide additional novel views, we set the corresponding $V_{\mathrm{novel}}=0$. For robotic manipulation datasets, we sample sparse temporal sequences from diverse task scenarios to cover different object layouts, robot states, and occlusion patterns.

\paragraph{GSWAM.}
For GSWAM, we first pretrain the model on action-free robot demonstration data to enhance its 3DGS scene generation capability. Specifically, we sample 30k demonstration trajectories from the DROID~\cite{khazatsky2024droid} dataset and remove the action information, using them as action-free demonstrations. Since DROID does not provide camera depth information, this stage also allows us to evaluate the ability of GSWAM to leverage demonstration videos without actions, depth, or camera calibration information for pretraining. During pretraining, we set the action flow timestep to $t_a=0$, which fixes the action branch to pure noise, and only train the model for 3DGS scene generation. Through this pretraining stage, the model learns a general 3DGS scene distribution and future scene generation priors.
Afterwards, we train GSWAM on LIBERO, RLBench, and real-world robotic scenarios, respectively. At this stage, we independently sample flow timesteps for the scene latents and actions, and jointly predict the velocity fields of future scene latents and actions, thereby learning the joint distribution between future 3D scene changes and robot actions. This training strategy demonstrates the potential of GSWAM to learn 3D scene dynamics priors from action-free demonstration videos, and provides a possible direction for leveraging Internet-scale video data for robotic 3D WAM pretraining.

\subsection{Implementation Details}

At each inference step, the model predicts an action sequence with a horizon of $H=16$ and executes the first $8$ actions. 
For future scene prediction, we uniformly sample $2$ future time steps within the prediction horizon and predict the corresponding future 3DGS scenes. 
In the LIBERO and real-world experiments, the input observation resolution is $256\times256$, while in the RLBench experiments, the input observation resolution is $128\times128$. 
The detailed experimental parameters are shown in Table~\ref{tab:gswam_hyperparameters}. 
Given multi-view observations at a resolution of $256\times256$, GSWAM takes approximately $65$ ms to construct the Gaussian grid using the feed-forward 3DGS reconstruction model. 
GSVAE then encodes the Gaussian grid, with a runtime comparable to that of a standard image VAE, taking approximately $40$ ms. 
Including Gaussian grid construction, GSVAE encoding, and the subsequent GSWAM generation process, a single inference pass takes approximately $634$ ms on the LIBERO benchmark. 
All experiments are conducted on an Intel Xeon Silver 4316 @ 2.30GHz CPU and an NVIDIA A100-PCIE-40GB GPU.

\begin{table*}[h]
    \centering
    \caption{Implementation details and hyperparameters of GSWAM.}
    \scriptsize
    \renewcommand{\arraystretch}{1.0}
    \setlength{\tabcolsep}{18pt}
    \begin{tabular}{l|c}
        \toprule
        \textbf{Parameter} & \textbf{Value} \\
        \midrule
        Action Length $H$ & $16$ \\
        Rollout Length & $8$ \\
        Observation Length & $2$ \\
        Grid Shape & $(256, 256, 14)$ \\
        Latent Grid Shape & $(32, 32, 16)$ \\
        Hidden Size & $1152$ \\
        Layers & $28$ \\
        Attention Heads & $16$ \\
        Optimizer & AdamW \\
        Learning Rate & $1\times10^{-4}$ \\
        Batch Size & $128$ \\
        $\beta$ Values & $[0.9, 0.999]$ \\
        Weight Decay & $1\times10^{-8}$ \\
        $\lambda_o$ & $1.0$ \\
        $\lambda_a$ & $1.0$ \\
        $\lambda_{corr}$ & $0.1$ \\
        $\lambda_r$ & $1.0$ \\
        $\lambda_k$ & $1\times10^{-6}$ \\
        \bottomrule
    \end{tabular}
    \label{tab:gswam_hyperparameters}
\end{table*}

\subsection{Additional Ablation Studies}
\label{app:additional_ablation}

To further investigate the sources of performance gains, we conduct
additional ablation studies on training objectives, observation modalities,
and pretraining, as summarized in Table~\ref{tab:additional_ablation}.

\begin{table}[t]
\centering
\caption{Ablations on training objectives, sensing, and pretraining.
M/S denote multi-view and single-view settings, respectively.}
\label{tab:additional_ablation}
\begin{tabular}{llc}
\toprule
Benchmark & Variant & Avg. (\%) \\
\midrule
\multirow{4}{*}{LIBERO}
& GSWAM w/ action-only objective & 76.1 \\
& GSWAM w/ 1 external RGB & 79.8 \\
& GSWAM w/ 1 external RGB-D & 81.6 \\
& \textbf{GSWAM (ours)} & \textbf{85.4} \\
\midrule
\multirow{2}{*}{RLBench}
& GSWAM w/o pretrain (M/S) & 72.7 / 62.1 \\
& \textbf{GSWAM (ours, M/S)} & \textbf{74.3 / 65.7} \\
\bottomrule
\end{tabular}
\end{table}

Ablations in the main paper show that 3D-aware spatial modeling improves
performance. Table~\ref{tab:additional_ablation} shows that action-only
training causes a clear drop, while GSWAM outperforms 3DGS baselines
that model scenes and actions separately, supporting joint scene--action
modeling.
Small-scale pretraining provides only limited gains and mainly validates
learning 3DGS dynamics from action-free data, as GSWAM still outperforms
other RLBench baselines without pretraining.
Multiple views and depth improve performance, but GSWAM still outperforms
2D baselines under single-view RGB input, indicating that the gains
cannot be fully attributed to sensing advantages and also benefit from
the unified 3D representation and the geometric priors encoded by
GSVAE and the feed-forward reconstructor.
In single-view RLBench, the reconstructor mainly relies on its reconstruction
prior, with depth used for alignment. Compared with unstructured point clouds,
GSVAE compresses Gaussian grids into structured latents better suited for
diffusion. Unlike direct RGB-D, GSVAE leverages multi-view rendering
supervision to improve latent geometric consistency while preserving
a strong 3D prior under single-view input.

\subsection{Visualization Results}

\paragraph{World model.}

\begin{figure*}[h]
    \centering
    \includegraphics[width=0.98\linewidth]{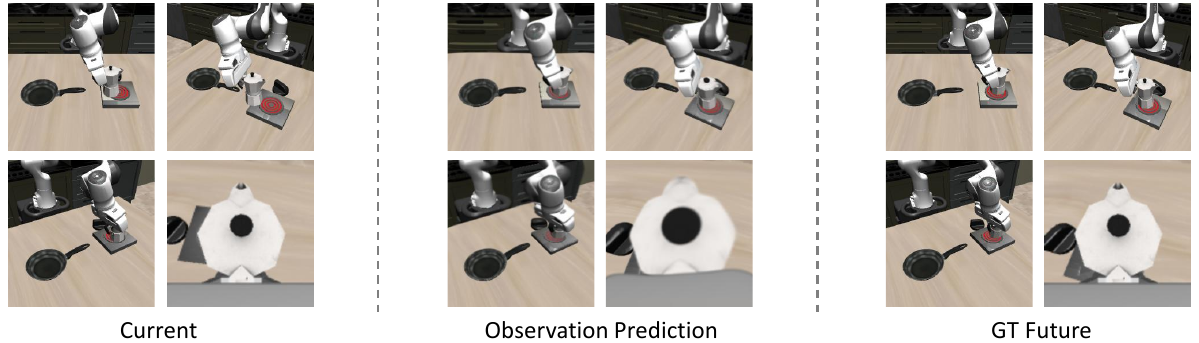}
    \caption{ Input-view rendering results of future 3DGS scenes predicted by GSWAM. Given the current observation and future action sequence, GSWAM predicts the future 3DGS scene and renders it from the target viewpoint.
    }
    \label{fig:worldmodel_4views}
\end{figure*}

\begin{figure*}[h]
    \centering
    \includegraphics[width=0.98\linewidth]{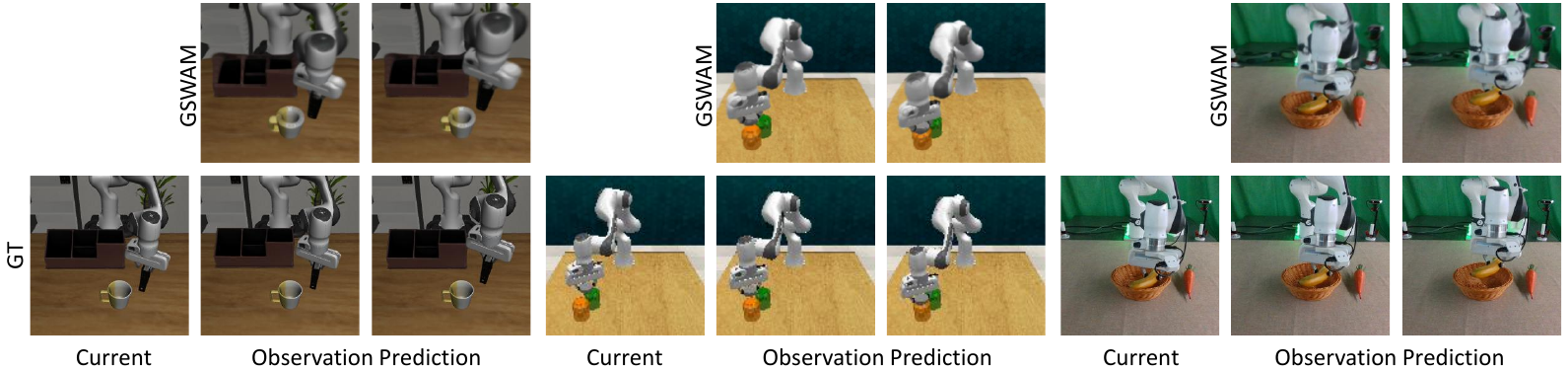}
    \caption{ Action-conditioned world modeling results of GSWAM on LIBERO, RLBench, and real-world scenes.
    }
    \label{fig:worldmodel2}
\end{figure*}

\begin{figure*}[h]
    \centering
    \includegraphics[width=0.98\linewidth]{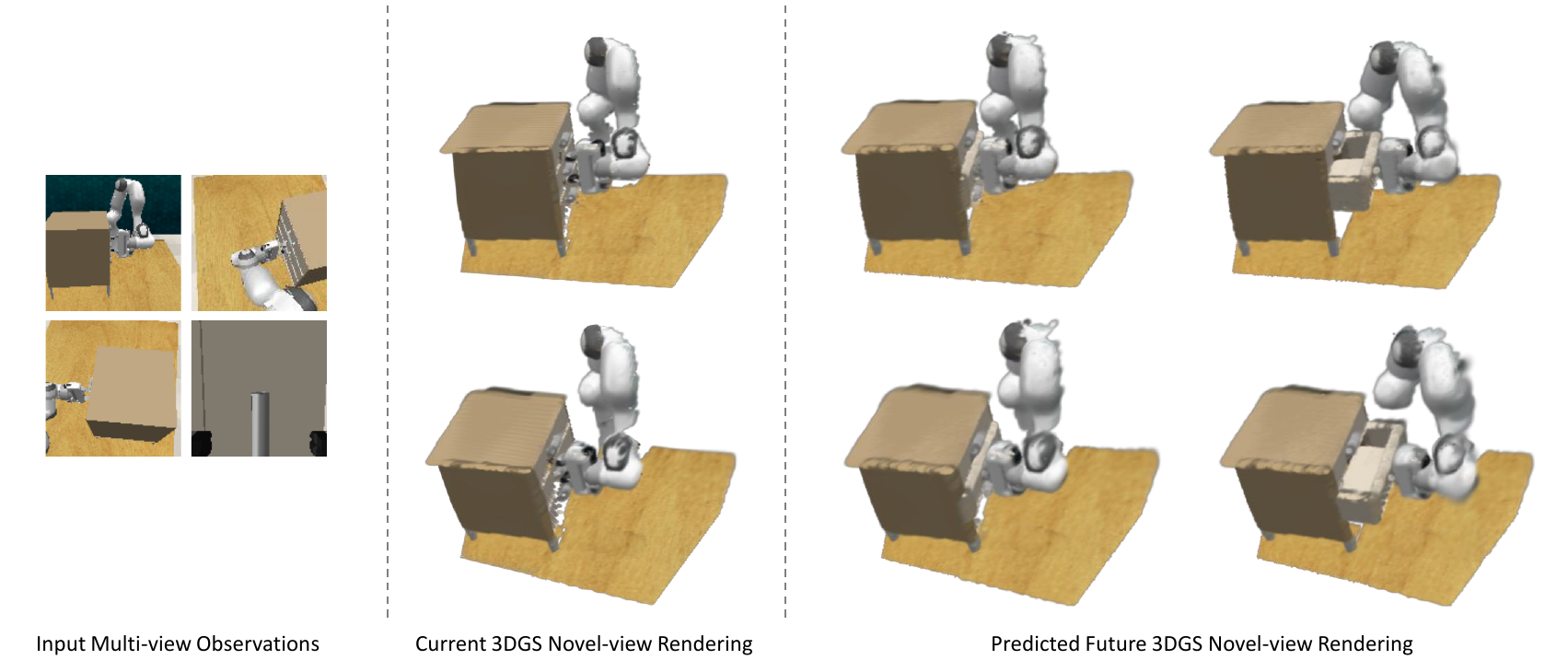}
    \caption{Novel-view rendering results of the action-conditioned world model. 
    For each example, we show the input multi-view observations, the novel-view rendering of the reconstructed current 3DGS, and the novel-view rendering of the predicted future 3DGS. 
    }
    \label{fig:worldmodel_novel}
\end{figure*}

We present additional qualitative results of GSWAM on the action-conditioned world modeling task, as shown in Fig.~\ref{fig:worldmodel2}. Furthermore, we render the future 3DGS scenes predicted by GSWAM from the input observation views and report the corresponding results in Fig.~\ref{fig:worldmodel_4views}, which evaluates the prediction quality under observed viewpoints.
In addition, we provide novel-view visualizations. Specifically, given multi-view observations, we first reconstruct the current 3DGS scene. Then, conditioned on a future action sequence, GSWAM predicts the future 3DGS scene and renders it from novel viewpoints that are not used as input observations to obtain the corresponding future images. To better highlight task-relevant foreground changes, we crop out irrelevant background regions during novel-view rendering. The results are shown in Fig.~\ref{fig:worldmodel_novel}. These visualizations demonstrate that GSWAM can not only predict future frames under input viewpoints, but also generate future 3D scenes with cross-view geometric consistency, further validating its capability for action-conditioned world modeling in 3D space.

\begin{figure*}[h]
    \centering  
    
    \includegraphics[width=0.98\textwidth]{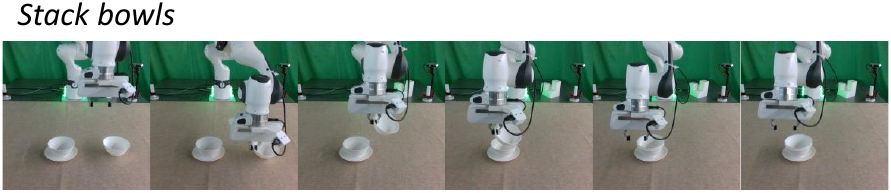}
    \caption{Visualization of GSWAM on real-world tasks.
    }
    \label{fig:realworld1} 
\end{figure*}

\begin{figure*}[h]
    \centering  
    
    \includegraphics[width=0.98\textwidth]{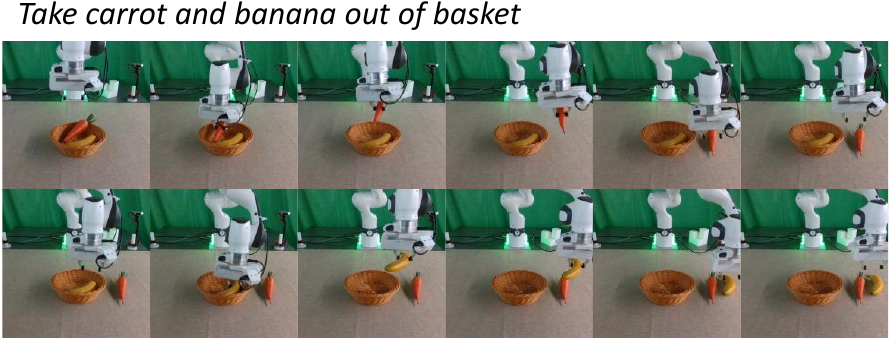}
    \caption{Visualization of GSWAM on real-world tasks.
    }
    \label{fig:realworld2} 
\end{figure*}

\paragraph{Real-world.} 
We present qualitative visualization results of GSWAM in real-world robotic experiments. As shown in Figs.~\ref{fig:realworld1} and~\ref{fig:realworld2}, we provide key execution frames for five real-world manipulation tasks, demonstrating the execution process of the model under different object interactions and manipulation skills.

\begin{figure*}[h]
    \centering  
    
    \includegraphics[width=0.98\textwidth]{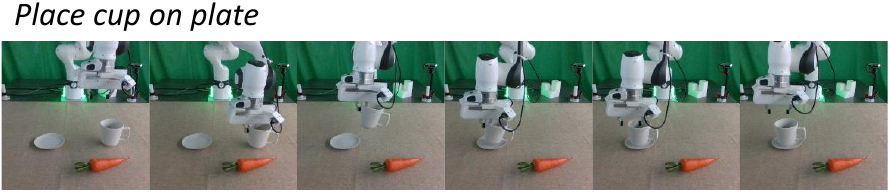}
\end{figure*}

\begin{figure*}[h]
    \centering  
    
    \includegraphics[width=0.98\textwidth]{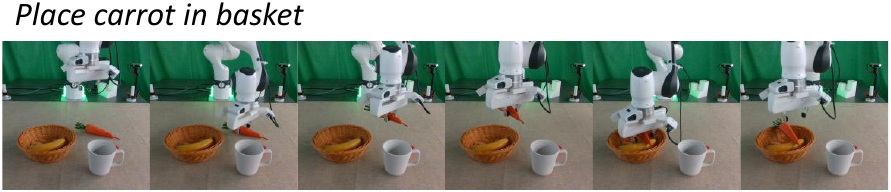}
\end{figure*}

\begin{figure*}[h]
    \centering  
    
    \includegraphics[width=0.98\textwidth]{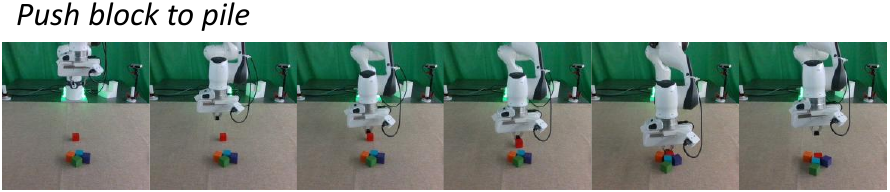}
\end{figure*}

\end{document}